\documentclass[runningheads]{llncs}
\usepackage[T1]{fontenc}
\IfFileExists{newtxtext.sty}{\usepackage{newtxtext}\usepackage[varvw]{newtxmath}}{\usepackage{mathptmx}}
\usepackage{graphicx,booktabs,array,amsmath,url,float,microtype,enumitem}
\usepackage{cite}
\usepackage[colorlinks=true,citecolor=blue,linkcolor=black,urlcolor=black]{hyperref}
\newcommand{\methodname}{JEPGeR}
\title{\methodname{}: Joint-Embedding Prediction for 3D Fetal Brain MRI Generation from Radiology Reports}
\titlerunning{\methodname{}: Joint-Embedding Prediction for Fetal Brain MRI}
\author{Yijin Li\inst{1} \and Zixuan Deng\inst{2} \and Hongjia Yang\inst{1} \and Ruiqi Liu\inst{1} \and Zihan Li\inst{1} \and Yifei Chen\inst{1} \and Xuguang Bai\inst{1} \and Yi Liao\inst{3} \and Haibo Qu\inst{3} \and Mingxuan Liu\inst{1} \and Qiyuan Tian\inst{1}}\authorrunning{Y. Li et al.}\institute{Tsinghua University \and Beijing University of Posts and Telecommunications \and Sichuan University}

\begin{document}
\maketitle
\begin{abstract}
Fetal brain magnetic resonance imaging (MRI) provides a quantitative basis for assessing prenatal neurodevelopment and characterizing congenital anomalies. Nonetheless, representative three-dimensional (3D) datasets remain scarce due to acquisition challenges, data-sharing restrictions, and limited clinical coverage. Compared with mask- or parameter-conditioned methods, radiology report-guided image generation specifies gestation-dependent brain morphology, sequence contrast, lesion laterality, and quantitative biometry without additional annotations at inference. However, as weak early anatomical constraints in diffusion and flow matching favor population-averaged normal anatomy, report-guided 3D fetal brain MRI models accurately reproducing developmental morphology and focal pathology remain lacking. To address this gap, we propose JEPGeR, a report-guided generative framework that combines joint-embedding predictive architectures (JEPAs) with conditional flow matching. Although JEPAs learn structured semantics without reconstructing voxel-level noise, prior generative JEPAs neither support heterogeneous radiology reports with quantitative biometry nor couple predicted anatomical representations directly to 3D velocity decoding. JEPGeR separately encodes qualitative findings, acquisition metadata, and lateral ventricular widths to derive semantic and spatial constraints via dual-level semantic fusion and 3D tissue layout prediction. It further strengthens anatomical constraints during generation by predicting anatomical representations of clean MRI volumes from noisy, partially masked inputs and using these representations to directly modulate multiscale velocity decoding. In extensive experiments on a large-scale retrospective dataset of 12,227 dual-sequence image-report pairs, JEPGeR outperformed seven adapted 3D synthesis baselines (e.g., MAISI-v2, MedSynV2, and RAGText2CT), ranking first in 3D anatomical fidelity, report alignment, and biometric accuracy in both sequences. Its localized anatomical control, gestational consistency, and clinical concordance were further demonstrated in counterfactual editing, mechanistic analysis, developmental centile modeling, and blinded radiological assessment. Overall, JEPGeR establishes a practical framework for constructing diverse synthetic cohorts to advance research on fetal neurodevelopment and rare congenital anomalies. 
\href{https://anonymous.4open.science/r/JEPGeR-EED2/}{\textcolor{blue}{Code}}.

\keywords{Fetal brain MRI \and Report-conditioned image generation \and Joint-embedding predictive architecture \and Flow matching \and Prenatal development}
\end{abstract}

\section{Introduction}
With its high soft-tissue contrast, fetal brain MRI complements prenatal ultrasound in assessing cortical maturation, volumetric growth, and congenital anomalies~\cite{orig1,orig2}. Rapid acquisition of thick 2D slices reduces within-slice motion artifacts, and slice-to-volume reconstruction (SVR) corrects misalignment between slices to recover isotropic 3D volumes~\cite{orig7}. However, clinical indications for scanning, demanding acquisition and preprocessing, and privacy restrictions on data sharing across centers limit access to such volumes. Growth data remain scarce for many congenital disorders~\cite{orig4}. Moreover, brain morphology changes rapidly with gestational age (GA)~\cite{orig2,orig8}, and turbo spin echo (TSE) and balanced turbo field echo (BTFE) produce distinct contrasts. Few cases may therefore represent a given combination of GA, sequence, and abnormality.

Conditional synthesis could help address this scarcity. Tissue segmentation maps guide fetal brain MRI generation~\cite{orig2,orig6} but require spatial annotations. Other methods generate brain MRI from attributes such as GA~\cite{orig17,morphldm}, yet unable to specify a focal abnormality. Free-text reports often identify the dilated lateral ventricle and give its atrial width in millimeters. Combined with acquisition metadata, these findings could guide synthesis without additional annotations at inference. Yet the noisy input initially provides little anatomical information in pixel-space diffusion~\cite{ddpm}, latent diffusion~\cite{rombach2022}, or flow matching~\cite{orig14}. The generative objective alone does not explicitly constrain early features to encode individual anatomy~\cite{repa}. When normal examinations predominate, the generator may favor common anatomy and obscure focal abnormalities or their laterality.

One way to guide generation when noise dominates is to predict clean anatomical features. Joint-embedding predictive architectures (JEPAs) predict embeddings of masked regions from visible context using clean features as targets~\cite{orig11,vjepa}. This allows the model to infer structure without reconstructing noise voxel by voxel. Generative transformers use masked feature prediction or early representation alignment for natural images and adult brain MRI~\cite{djepa,jepat,meddjepa,repa}, without leveraging information in free-text report. 
For fetal MRI, the challenge is to use these predictions to reproduce both the qualitative findings and the measurements in a report. 

To fill this gap, we propose JEPGeR for report-guided 3D fetal brain MRI synthesis. JEPGeR combines conditional flow matching with masked joint-embedding prediction in a latent space adapted to fetal MRI. We regularize the predicted features against collapse and use them to modulate the multiscale velocity decoder directly. JEPGeR integrates report clauses and acquisition metadata through global modulation and patch-level attention. A predicted 3D tissue layout and side-specific width fields localize the reported measurements. Our clinical cohort included 12,227 image-report pairs spanning TSE and BTFE. We probed how intermediate features guide synthesis at different noise levels and compared JEPGeR with seven adapted baselines. JEPGeR achieved the highest 3D anatomical fidelity, report alignment, and ventricular width accuracy for both sequences. These results support the use of synthetic cohorts to compare degrees of ventricular dilatation at the same stage of fetal brain development.

\section{Related Work}
\paragraph{\textup{\textbf{Conditional 3D medical image synthesis.}}}
Many conditional 3D generators use anatomical maps or a few attributes. MAISI-v2~\cite{orig16} conditions rectified flow on voxel spacing and masks for local control. For brain MRI, FlowLet~\cite{orig17} uses age-conditioned wavelet flow matching, whereas MorphLDM~\cite{morphldm} deforms learned templates via age- and sex-conditioned latent diffusion. Free-text methods have focused mainly on chest CT. GenerateCT~\cite{orig5} predicts coarse tokens from text before cascaded super-resolution. MedSynV2~\cite{orig18} conditions a diffusion transformer on reports and segmentation prompts. RAGText2CT~\cite{ragtext2ct} retrieves layouts from similar reports to guide latent synthesis, and CTTok~\cite{cttok} generates volume tokens autoregressively and refines the seams.

\paragraph{\textup{\textbf{JEPAs and collapse prevention.}}}
From visible context, I-JEPA~\cite{orig11} predicts embeddings of masked spatial patches and V-JEPA~\cite{vjepa} predicts those of masked spatiotemporal patches. To reduce reliance on heuristics for preventing collapse, LeJEPA~\cite{sigreg} introduces sketched isotropic Gaussian regularization (SIGReg), which encourages an isotropic distribution of features by matching characteristic functions.

\paragraph{\textup{\textbf{Predictive representations for generation.}}}
D-JEPA~\cite{djepa} pairs masked 2D patch prediction with continuous diffusion heads. Med-D-JEPA~\cite{meddjepa} extends this approach to iterative adult brain MRI generation without clinical report or geometric conditioning. REPA~\cite{repa} aligns early transformer layers with a frozen external visual teacher to accelerate flow matching. For text-guided generation of natural images, JEPA-T~\cite{jepat} injects text at the predictor input and applies cross-attention after prediction.

\section{Method}
\begin{figure}[!htbp]
\centering\includegraphics[width=\linewidth]{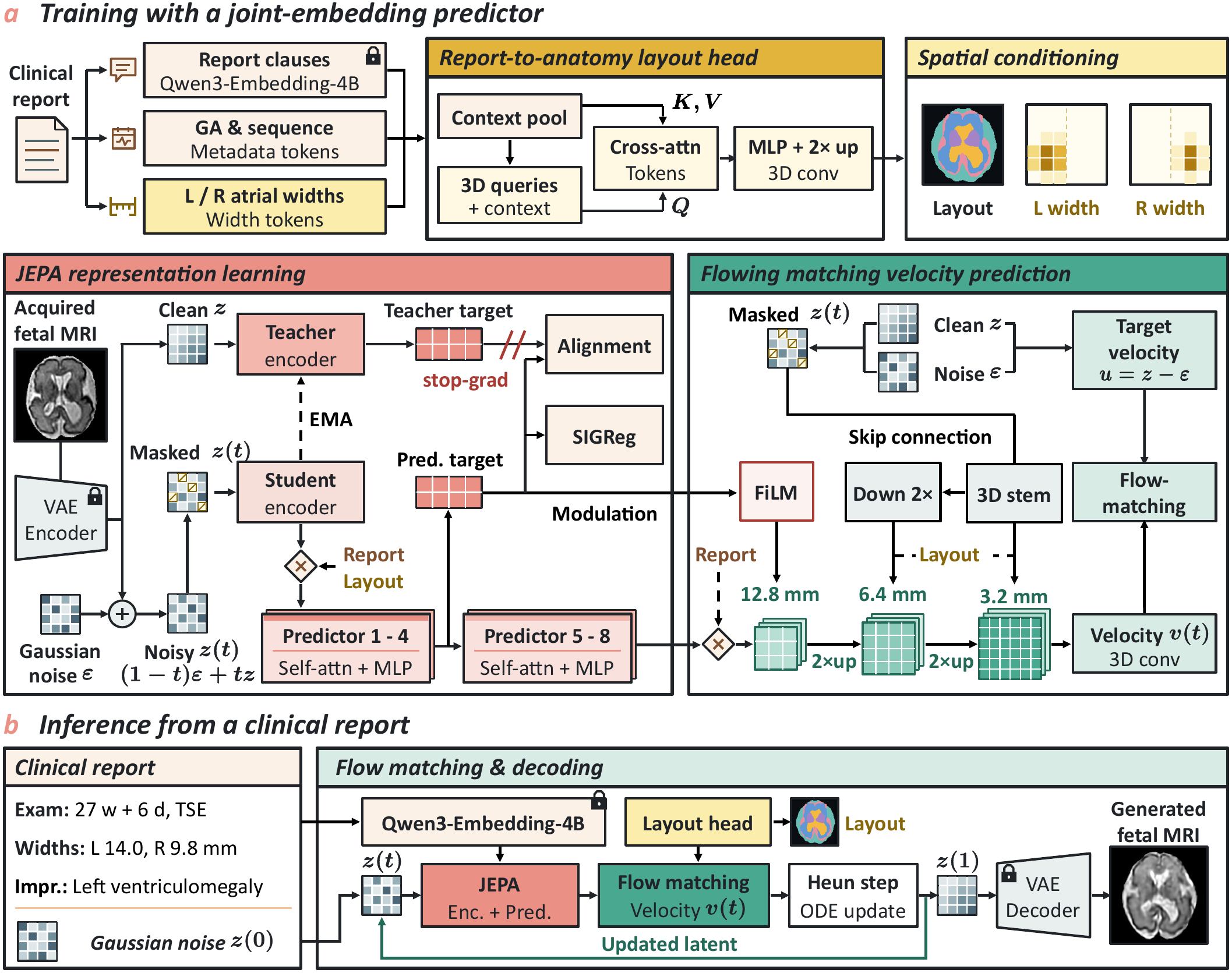}
\caption{Training and inference in JEPGeR. \textbf{a} Training: report clauses, GA/sequence, and L/R widths are encoded separately for the layout head (tissue layout and L/R width fields). The EMA teacher encodes clean latents; the student takes noisy, masked latents. Projected block-4 predictor features align with teacher targets under SIGReg and FiLM-modulate the velocity decoder. \textbf{b} Inference: Heun iterations update the latent before VAE decoding to 3D MRI.}\label{fig:jepa}
\end{figure}

Given a report and acquisition metadata, JEPGeR aims to generate a 3D fetal brain MR volume that reflects the specified GA and sequence and reproduces the reported findings and measurements (Fig.~\ref{fig:jepa}). Alongside report semantics, the model uses a 3D tissue layout and spatial fields for the atrial widths of the left and right lateral ventricles.

\subsection{Report Encoding and 3D Anatomical Layout Prediction}
To preserve numerical information alongside free text, we encode findings, acquisition metadata, and biometry separately. A frozen Qwen3-Embedding-4B encoder~\cite{orig13} extracts field- and clause-level embeddings $C_{\mathrm{txt}}$. We encode GA and sequence as two metadata tokens $C_{\mathrm{meta}}$ and concatenate them with the text embeddings to form $C=[C_{\mathrm{meta}},C_{\mathrm{txt}}]$. For each side $s\in\{L,R\}$, $w_s$ is the reported atrial width of the lateral ventricle in millimeters. We normalize this measurement as $\tilde w_s=(w_s-10)/8$ for feature encoding.

To link findings to 3D locations, the layout head predicts a tissue probability map $P=f_{\mathrm{layout}}(C,\tilde{\mathbf w})$ from the semantic condition $C$ and the side-specific width features $\tilde{\mathbf w}$. At each location, a query with a 3D positional encoding retrieves information from the report and width features through cross-attention. Upsampling and 3D convolutions yield the probabilities of seven tissue classes and background throughout the volume.

For each measured side, predicted posterior lateral-ventricle probabilities set the center as well as the anteroposterior and superior-inferior extents of a 3D Gaussian width field $W_s$, with left-right full width at half maximum $w_s$ ($\sigma_s=w_s/(2\sqrt{2\ln 2})$ in mm), while $W_s=0$ on unmeasured sides. Combining both fields with the centered layout yields the spatial condition $G=[P-\bar P,\; W_L,\; W_R]$,
where $\bar P$ is the training-set mean tissue layout; $P-\bar P$ captures individual deviations and $W_L, W_R$ localize the measurements for the image encoder and velocity decoder at their respective resolutions.

\subsection{Image Input Preparation and Dual-Level Semantic Fusion}
A frozen 3D MAISI variational autoencoder (VAE)~\cite{orig10} adapted to fetal MRI encodes the acquired volume as a normalized latent $z_1$. Fourfold compression along each axis increases the sampling interval from 0.8 to 3.2\,mm. We sample $z_0\sim\mathcal N(0,\mathbf I)$ and define a straight flow path from this Gaussian noise to the clean latent $z_1$~\cite{orig14}. At time $t\in[0,1]$ on this path, the noisy latent and the target velocity are
\begin{equation}
z_t=(1-t)z_0+tz_1,\qquad u_t=z_1-z_0 .
\end{equation}
We partition $z_t$ into nonoverlapping 3D patches of $4^3$ latent cells each. During training, we replace the content features of randomly selected patches with a shared learnable vector. We then add 3D positional encodings to all patches to form $X_t$. This patch sequence retains the locations of masked regions so that the model can infer their anatomical representations from visible patches and the report.

For global fusion, learnable queries pool $C$ through attention. Adding the time embedding $\phi(t)$ yields $g=\operatorname{Pool}(C)+\phi(t)$, which modulates each encoder and predictor block. For local fusion, we follow JEPA-T~\cite{jepat} in introducing text before and after prediction. At both points, we apply cross-attention so that each patch can draw on individual report clauses and the acquisition metadata in $C$:
\begin{equation}
H_0=\operatorname{CrossAttn}_{\mathrm{in}}(f_{\mathrm{enc}}(X_t,g,G),C),\qquad
F_{\mathrm{out}}=\operatorname{CrossAttn}_{\mathrm{out}}(H_8,C).
\end{equation}
Here $H_0$ denotes the predictor input, $H_8$ the output of its final block, and $F_{\mathrm{out}}$ the fused report and image features passed to the velocity decoder.

\subsection{Masked Representation Prediction and Multiscale Velocity Decoding}
The encoder and predictor each comprise eight transformer blocks with a feature dimension of 768 and 12 attention heads. We initialize the image encoder from BrainIAC~\cite{brainiac}. To provide anatomical cues when noise dominates, we supervise an intermediate representation~\cite{repa}. We project the output $H_4$ of predictor block 4 (P4) into the teacher's feature space to obtain $\hat H$, an estimate of the clean anatomical representation. The teacher encodes the clean, unmasked MRI latent to produce the target $H^*$. We block gradients through the teacher and update its parameters by an exponential moving average (EMA) of the student encoder parameters with decay $0.9995$.

The final four predictor blocks refine the features for velocity decoding. We reshape and project $F_{\mathrm{out}}$ to obtain the decoder input $F$ on a 12.8\,mm grid. In parallel, a zero-initialized projection of $\hat H$ yields a scale and a shift $(\gamma,\beta)$ at each location. Feature-wise linear modulation (FiLM) then acts on the decoder input as follows:
\begin{equation}
(\gamma,\beta)=f_{\mathrm{mod}}(\hat H),\qquad F'=(1+\gamma)\odot F+\beta .
\end{equation}
Here $\odot$ denotes elementwise multiplication. FiLM initially leaves $F$ unchanged. Both alignment and SIGReg act on the same features $\hat H$ that directly modulate the decoder.

A change of several millimeters in ventricular width can occur within one 12.8\,mm patch. To resolve finer structures, the 3D U-Net velocity decoder upsamples the modulated features first to a 6.4\,mm grid and then to a 3.2\,mm grid. At each stage, skip connections fuse convolutional features extracted from $z_t$ at the corresponding scale under the same patch mask. The decoder predicts a velocity field $v_\theta$ on the grid of $z_t$.

\subsection{Joint Training and Inference}
For joint training, we define the following six loss terms:
\begin{equation}
\begin{alignedat}{2}
&\mathcal L_{\mathrm{align}}=\operatorname{mean}_i(\omega_i\,\ell_i),\quad &&\mathcal L_{\mathrm{SIGReg}}=\operatorname{mean}\bigl(\varphi\,|\hat\varphi-\varphi|^2\bigr),\\
&\mathcal L_{\mathrm{layout}}=\mathrm{CE}_{\mathrm{weighted}}(P,Y)+1-\overline{\mathrm{Dice}}(P,Y),\quad &&\mathcal L_{\mathrm{width}}=\operatorname{mean}_{s\in\mathcal S}|\hat w_s-w_s|,\\[2pt]
&\mathcal L_{\mathrm{flow}}=\frac{\sum_{j\in\mathcal V}a_j\,\operatorname{MSE}(v_{\theta,j},u_{t,j})}{\sum_{j\in\mathcal V}a_j},\quad &&\mathcal L_{\mathrm{grad}}=\operatorname{mean}_d\bigl[\operatorname{mean}(|\Delta_d e|)\bigr],
\end{alignedat}
\end{equation}
and combine them in a single weighted objective:
\begin{equation}
\mathcal L=\mathcal L_{\mathrm{flow}}+\lambda_{\mathrm{grad}}\mathcal L_{\mathrm{grad}}
+\lambda_{\mathrm{lay}}\mathcal L_{\mathrm{layout}}+\lambda_w\mathcal L_{\mathrm{width}}
+\lambda_{\mathrm{repr}}\bigl(\mathcal L_{\mathrm{align}}+\lambda_{\mathrm{sig}}\mathcal L_{\mathrm{SIGReg}}\bigr).
\end{equation}

$\mathcal L_{\mathrm{align}}$ averages the channel-wise smooth $L_1$ error $\ell_i$ between $\hat H$ and $H^*$ at patch $i$, weighted by $\omega_i=0.2+0.8(1-t_i)^2$ (with sample flow time $t_i$) to emphasize noisier states.

$\mathcal L_{\mathrm{SIGReg}}$~\cite{sigreg} prevents collapse by projecting up to 2,048 valid predicted patches onto 64 random unit directions and matching their empirical characteristic function $\hat\varphi$ to the standard Gaussian target $\varphi(\xi)=e^{-\xi^2/2}$ across nine evenly spaced frequencies $\xi\in[0,3]$.

$\mathcal L_{\mathrm{layout}}$ supervises $P$ against target class fractions $Y$ obtained by average-pooling FetalSynthSeg labels~\cite{orig9} onto the layout grid. Normalized cross-entropy weights each cell by its valid fraction and class (downweighting background and upweighting small structures such as ventricles), combined with mean seven-class foreground Dice loss.

$\mathcal L_{\mathrm{width}}$ aligns the layout-estimated posterior ventricular width $\hat w_s$ with the reported $w_s$ (in mm) over measured sides $s\in\mathcal S\subseteq\{L,R\}$. Specifically, $\hat w_s$ converts the squared-probability-weighted lef-right coordinate variance in each axial slice to an equivalent millimeter width and averages across slices weighted by squared slice probability mass.

$\mathcal L_{\mathrm{flow}}$ averages channel-wise squared velocity errors over visible, valid latent cells $j\in\mathcal V$, weighted by $a_j$ (one plus an abnormality weight derived from report findings and tissue labels).

$\mathcal L_{\mathrm{grad}}$ enforces local spatial consistency and suppresses patch-boundary artifacts by penalizing adjacent-cell differences $|\Delta_d e|$ in the straight-path endpoint error $e=(1-t)(v_\theta-u_t)$ across channels and visible, valid neighbor pairs along each axis $d$, averaged over the three axes (empty axes contribute zero).

At inference (Fig.~\ref{fig:jepa}b), we derive $C$ and $G$ from the report and start from Gaussian noise $z_0$. We integrate $\mathrm dz_t/\mathrm dt=v_{\mathrm{guided}}(z_t,t;C,G)$ on the full unmasked latent grid using 50 steps of Heun's method. At each step, the report and spatial conditions guide velocity prediction. The frozen VAE decodes the endpoint $\hat z_1$ into a 3D fetal brain MR volume.

\section{Experiments and Results}
\subsection{Experimental Setup}
\textbf{Data and preprocessing.} With institutional review board approval, we retrospectively collected 7,965 fetal brain MRI examinations at 21--38 weeks of gestation and their corresponding Chinese radiology reports. We reconstructed the images at 0.8\,mm isotropic resolution using NeSVoR~\cite{orig7} and rigidly registered the volumes to age-matched atlases~\cite{orig8} on a $135\times189\times155$ grid. FetalSynthSeg~\cite{orig9} segmented seven tissue classes for layout supervision and evaluation. The cohort is split by patient into 7,000 training cases (10,710 volumes), 866 validation cases (1,324 volumes), and 99 test cases (193 volumes, comprising 96 TSE and 97 BTFE volumes).

\begin{figure}[t]
\centering\includegraphics[width=\linewidth]{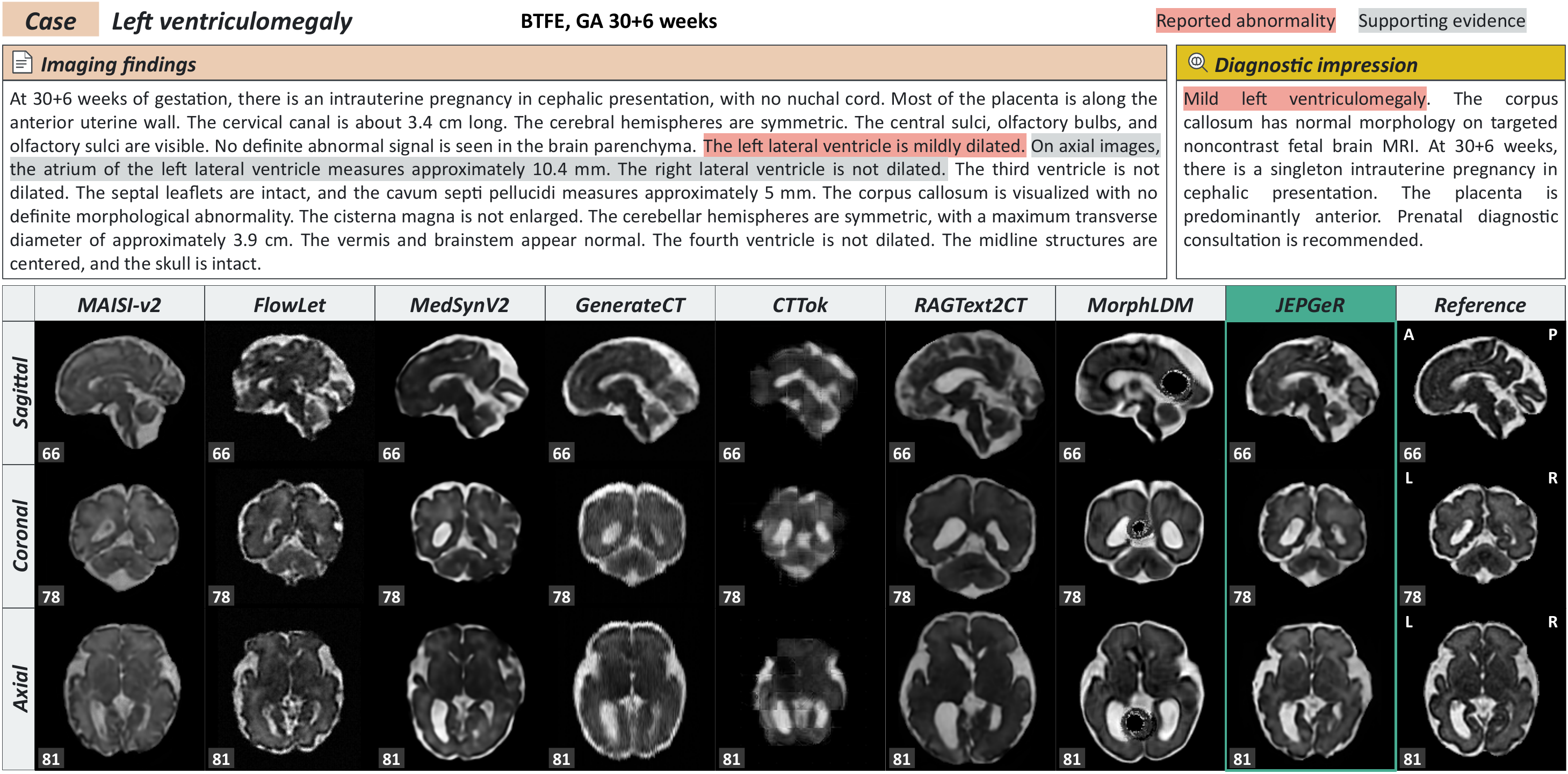}
\caption{Mild left ventriculomegaly in a held-out BTFE case at 30 weeks and 6 days. The reported atrial width of the left lateral ventricle was approximately 10.4\,mm. Top: English translations of the findings and impression from the Chinese report, with the primary abnormality in red and supporting and contralateral findings in gray. Bottom: matched sagittal, coronal, and axial slices from seven baselines, JEPGeR, and the acquired reference, with slice indices in the corners.}\label{fig:examples}
\end{figure}

\textbf{Implementation details.} The loss weights were set to $\lambda_{\mathrm{grad}}=0.03$, $\lambda_{\mathrm{lay}}=0.65$, $\lambda_w=0.56/8$, $\lambda_{\mathrm{repr}}=0.20$, and $\lambda_{\mathrm{sig}}=0.25$. Flow time followed a logit-normal distribution ($\mu=0.5$, $\sigma=1.0$). JEPGeR was optimized with AdamW for 100,000 steps using a cosine learning rate schedule with a base rate of $1.5\times10^{-4}$. At inference, text guidance fell linearly from 2 to 1 over the first 25 steps, and width guidance remained at 1.

\subsection{Comparison with Baseline Methods}
JEPGeR was compared with the seven 3D medical image generation baselines described in Section~2 on the same 99 test cases. For each baseline, the model was fine-tuned from released pretrained weights on a common subset of 795 fetal MRI cases for domain adaptation with training steps matched to JEPGeR. Each method generated a total of 965 TSE and BTFE volumes using the same five fixed random seeds.

\begin{table}[t]
\caption{JEPGeR and seven baselines on the test set. For each metric and sequence, the \textbf{best} result is bold and the \underline{second best} is underlined.}\label{tab:comparison}
\centering\fontsize{9pt}{9.4pt}\selectfont\setlength{\aboverulesep}{0.30ex}\setlength{\belowrulesep}{0.32ex}
\begin{tabular}{@{}>{\raggedright\arraybackslash}p{.185\linewidth}@{}*{8}{>{\centering\arraybackslash}p{\dimexpr.815\linewidth/8\relax}@{}}}\toprule
\raisebox{-8pt}[0pt][0pt]{Method} & \multicolumn{2}{c}{\textbf{Distribution}} & \multicolumn{2}{c}{\textbf{Paired fidelity}} & \multicolumn{2}{c}{\textbf{Tissue quality}} & \multicolumn{2}{c}{\textbf{Report match}} \\
\cmidrule(lr){2-3}\cmidrule(lr){4-5}\cmidrule(lr){6-7}\cmidrule(l){8-9}
& FID$\downarrow$ & FVD$\downarrow$ & LPIPS$\downarrow$ & SSIM$\uparrow$ & Dice$\uparrow$ & TCT$\uparrow$ & HLIP$\uparrow$ & MAE$\downarrow$ \\
\midrule\multicolumn{9}{@{}l}{\textbf{TSE}}\\[1pt]
MAISI-v2 & 130.6 & 861.4 & 0.2234 & 0.1276 & 0.5346 & 0.6812 & 7.912 & 3.932 \\
FlowLet & 189.5 & 1063 & 0.2199 & 0.1438 & 0.6312 & 0.6805 & 12.82 & 3.867 \\
MedSynV2 & 115.5 & 449.5 & \underline{0.1874} & 0.2066 & \underline{0.6523} & 0.6327 & 13.22 & 4.319 \\
GenerateCT & 143.2 & 825.4 & 0.2825 & \underline{0.2367} & 0.6513 & 0.3500 & 13.38 & 2.934 \\
CTTok & 210.2 & 1153 & 0.3815 & 0.1194 & 0.4639 & 0.2939 & 7.303 & 5.295 \\
RAGText2CT & \textbf{71.30} & \underline{312.7} & 0.2167 & 0.1500 & 0.5536 & \textbf{1.062} & \underline{14.79} & \underline{2.861} \\
MorphLDM & 131.4 & 832.6 & 0.2454 & 0.1633 & 0.5634 & \underline{0.8982} & 9.241 & --- \\
\methodname{} & \underline{81.14} & \textbf{212.6} & \textbf{0.1541} & \textbf{0.2534} & \textbf{0.6987} & 0.8152 & \textbf{18.04} & \textbf{2.106} \\
\midrule\multicolumn{9}{@{}l}{\textbf{BTFE}}\\[1pt]
MAISI-v2 & 136.6 & 928.1 & 0.2396 & 0.1331 & 0.5329 & \textbf{0.6807} & 8.081 & 3.754 \\
FlowLet & 181.3 & 904.1 & 0.2317 & 0.1520 & 0.6260 & 0.3889 & \underline{12.48} & 4.859 \\
MedSynV2 & 120.6 & 369.5 & \underline{0.1998} & 0.2082 & 0.6227 & 0.2441 & 11.97 & 4.596 \\
GenerateCT & 140.1 & 618.0 & 0.2745 & \underline{0.2569} & \underline{0.6533} & 0.1165 & 10.30 & 2.839 \\
CTTok & 213.5 & 974.8 & 0.3863 & 0.1211 & 0.4403 & 0.1145 & 7.053 & 6.351 \\
RAGText2CT & \textbf{75.80} & \underline{222.8} & 0.2309 & 0.1568 & 0.5497 & 0.1598 & 12.35 & \underline{2.641} \\
MorphLDM & 143.3 & 760.2 & 0.2511 & 0.1681 & 0.5454 & \underline{0.4157} & 7.650 & --- \\
\methodname{} & \underline{84.25} & \textbf{194.1} & \textbf{0.1602} & \textbf{0.2744} & \textbf{0.6961} & 0.3976 & \textbf{15.97} & \textbf{1.959} \\
\bottomrule\end{tabular}

\end{table}

In the qualitative comparison (Fig.~\ref{fig:examples}), brain maturation appeared inconsistent with GA for RAGText2CT, and MAISI-v2 produced contrast atypical of BTFE. FlowLet omitted the reported abnormality. MedSynV2, GenerateCT, and CTTok showed indistinct tissue boundaries and local artifacts, and MorphLDM showed holes in the tissue. Like the acquired image, the JEPGeR volume showed asymmetric widening of the atrium of the left lateral ventricle and clearly defined sulci and cerebellar contours.

The quantitative comparison covered four domains. (1)~\textbf{Cohort distribution.} We compared generated and acquired images using Fr\'echet Inception distance (FID)~\cite{orig20} on central slices in three orthogonal planes and I3D-based Fr\'echet video distance (FVD)~\cite{orig22} on 32-slice volumes. (2)~\textbf{Paired image fidelity.} We measured learned perceptual image patch similarity (LPIPS)~\cite{orig19} in three planes and 3D structural similarity (SSIM) within the brain. (3)~\textbf{Tissue geometry and contrast.} We computed Dice overlap with the paired acquired volume for seven FetalSynthSeg tissue classes and the tissue contrast $t$-score (TCT)~\cite{orig23} between gray and white matter. TCT relates the intensity difference to within-tissue variation. (4)~\textbf{Clinical and biometric alignment.} We assessed image-report alignment with a frozen HLIP encoder~\cite{orig24} adapted to Chinese reports. We measured mean absolute error (MAE, mm) in ventricular atrial width across five matched targets from 8 to 16\,mm (120 jointly measurable conditions per sequence).

\begin{table}[!b]
\caption{Component ablations. \emph{w/o JEPA} removes JEPA supervision, \emph{w/o modulation} removes decoder FiLM, and \emph{w/o refinement} removes fine-scale conditioning. Markings follow Table~\ref{tab:comparison}.}\label{tab:ablations}
\centering\fontsize{9pt}{9.4pt}\selectfont\setlength{\aboverulesep}{0.30ex}\setlength{\belowrulesep}{0.32ex}
\begin{tabular}{@{}>{\raggedright\arraybackslash}p{.185\linewidth}@{}*{8}{>{\centering\arraybackslash}p{\dimexpr.815\linewidth/8\relax}@{}}}\toprule
\raisebox{-8pt}[0pt][0pt]{Variant} & \multicolumn{2}{c}{\textbf{Distribution}} & \multicolumn{2}{c}{\textbf{Paired fidelity}} & \multicolumn{2}{c}{\textbf{Tissue quality}} & \multicolumn{2}{c}{\textbf{Report match}} \\
\cmidrule(lr){2-3}\cmidrule(lr){4-5}\cmidrule(lr){6-7}\cmidrule(l){8-9}
& FID$\downarrow$ & FVD$\downarrow$ & LPIPS$\downarrow$ & SSIM$\uparrow$ & Dice$\uparrow$ & TCT$\uparrow$ & HLIP$\uparrow$ & MAE$\downarrow$ \\
\midrule\multicolumn{9}{@{}l}{\textbf{TSE}}\\[1pt]
w/o JEPA & \underline{80.36} & \textbf{194.3} & 0.1575 & 0.2342 & 0.6812 & 0.7883 & 17.87 & 2.496 \\
w/o modulation & \textbf{79.93} & 218.6 & \underline{0.1560} & 0.2448 & 0.6913 & 0.7749 & 17.80 & \underline{2.269} \\
w/o layout & 100.4 & 372.6 & 0.1724 & 0.2059 & 0.6481 & 0.7455 & 16.48 & 2.782 \\
w/o refinement & 88.05 & 221.5 & 0.1578 & \underline{0.2459} & \underline{0.6932} & \underline{0.8027} & \textbf{18.07} & 2.274 \\
w/o detail path & 136.7 & 757.8 & 0.1931 & 0.1863 & 0.6152 & 0.6137 & 13.84 & 2.363 \\
\methodname{} & 81.14 & \underline{212.6} & \textbf{0.1541} & \textbf{0.2534} & \textbf{0.6987} & \textbf{0.8152} & \underline{18.04} & \textbf{2.106} \\
\midrule\multicolumn{9}{@{}l}{\textbf{BTFE}}\\[1pt]
w/o JEPA & 84.80 & \textbf{179.8} & 0.1642 & 0.2579 & 0.6835 & 0.3780 & 15.68 & 2.345 \\
w/o modulation & \underline{84.35} & 194.9 & \underline{0.1609} & \underline{0.2716} & \underline{0.6938} & 0.3399 & \textbf{16.02} & \underline{2.021} \\
w/o layout & 100.5 & 337.1 & 0.1800 & 0.2281 & 0.6502 & 0.3268 & 15.33 & 2.686 \\
w/o refinement & 87.53 & 210.4 & 0.1646 & 0.2660 & 0.6910 & \underline{0.3814} & 15.79 & 2.048 \\
w/o detail path & 134.3 & 691.9 & 0.2001 & 0.1976 & 0.6211 & 0.2148 & 12.14 & 2.293 \\
\methodname{} & \textbf{84.25} & \underline{194.1} & \textbf{0.1602} & \textbf{0.2744} & \textbf{0.6961} & \textbf{0.3976} & \underline{15.97} & \textbf{1.959} \\
\bottomrule\end{tabular}

\end{table}

JEPGeR ranked first on six metrics in both TSE and BTFE (Table~\ref{tab:comparison}): FVD (212.6 and 194.1), LPIPS (0.1541 and 0.1602), SSIM (0.2534 and 0.2744), seven-tissue Dice (0.6987 and 0.6961), HLIP (18.04 and 15.97), and ventricular width MAE (2.106 and 1.959\,mm). JEPGeR ranked second in FID and third in TCT across both sequences, yet FID assesses only three unpaired slices and TCT ignores 3D boundary accuracy.

\subsection{Ablation Study}
We trained five variants for 100,000 steps each with identical seeds and test conditions (Table~\ref{tab:ablations}). In both sequences, removing JEPA supervision or decoder modulation increased LPIPS and width MAE and reduced SSIM, Dice, and TCT. Width MAE rose to 2.782\,mm (TSE) and 2.686\,mm (BTFE) without layout conditioning and to 2.274 and 2.048\,mm without fine-scale conditioning, respectively. Removing the detail path yielded the highest FVD and lowest SSIM and Dice.

\begin{figure}[!b]
\centering\includegraphics[width=\linewidth]{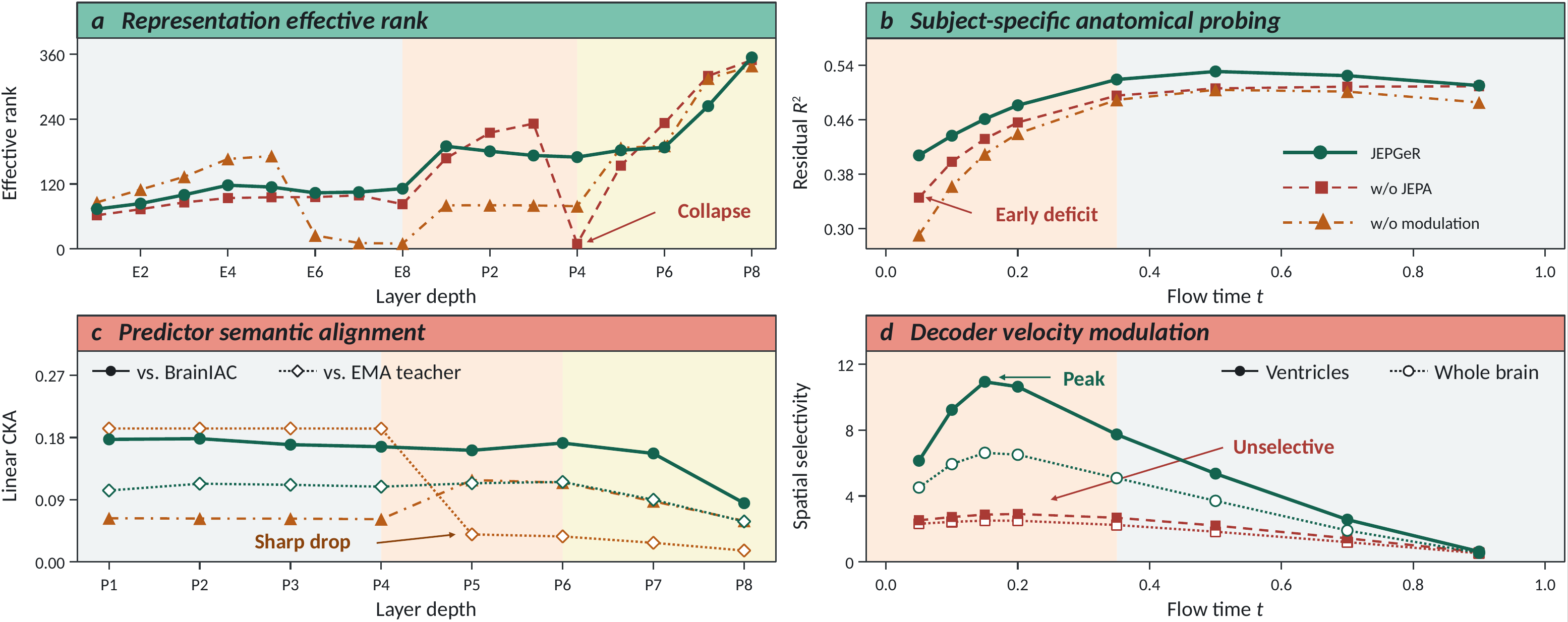}
\caption{Mechanistic analysis of predictive representations and decoder modulation. \textbf{a} Effective rank of patch features across encoder (E1--E8) and predictor (P1--P8) blocks at $t=0.15$; P4 supplies the modulation features. \textbf{b} Mean seven-tissue held-out $R^2$ of ridge probes predicting individual tissue deviations from P4 features without layout cues. \textbf{c} Linear CKA of predictor blocks at $t=0.15$ with frozen BrainIAC and each model's EMA teacher. \textbf{d} Spatial selectivity of FiLM velocity modulation across flow time, defined as the ventricle or whole-brain mean of voxelwise $\|\Delta v\|/\|v_{\mathrm{FiLM}}\|$ divided by the background mean when toggling FiLM with other inputs fixed.}\label{fig:mechanistic}
\end{figure}

\subsection{Mechanistic Analysis of Predictive Modulation}\label{sec:mechanistic}
JEPA supervision enabled the predictor to retain more information about individual anatomy at high noise levels. At $t=0.15$, the effective rank of the predictor features in the model without JEPA supervision dropped by 95.9\% from 231.7 at block 3 to 9.4 at block 4 at the layer where features are extracted and regularized, while JEPGeR retained an effective rank of 169.8 (Fig.~\ref{fig:mechanistic}a). After subtracting the mean anatomical template and disabling layout conditioning, ridge regression was used to predict individual deviations in tissue distribution from the model features. At $t=0.05$, JEPGeR achieved an $R^2$ of 0.408, a relative improvement of 18.0\% over the model without JEPA supervision and 40.4\% over the model without decoder modulation. These differences gradually narrowed as generation progressed along the flow path (Fig.~\ref{fig:mechanistic}b).

Using the predicted representations directly for velocity decoding helped preserve anatomical semantics and enhanced the spatial selectivity of local synthesis. Linear centered kernel alignment (CKA) showed that, without decoder modulation, the similarity between predictor and teacher representations fell sharply from 0.193 at block 4 to 0.040 at block 5. In JEPGeR, alignment with the teacher remained stable across blocks 4--6 (Fig.~\ref{fig:mechanistic}c). We then held all other decoder inputs fixed and switched FiLM on and off. Early in generation, JEPGeR modulated velocity more strongly in the ventricles. At $t=0.15$, the mean relative change in velocity in the ventricles was 10.9 times that in the background, compared with only 2.9 times after removing JEPA supervision (Fig.~\ref{fig:mechanistic}d).

\begin{figure}[!b]
\centering\includegraphics[width=\linewidth]{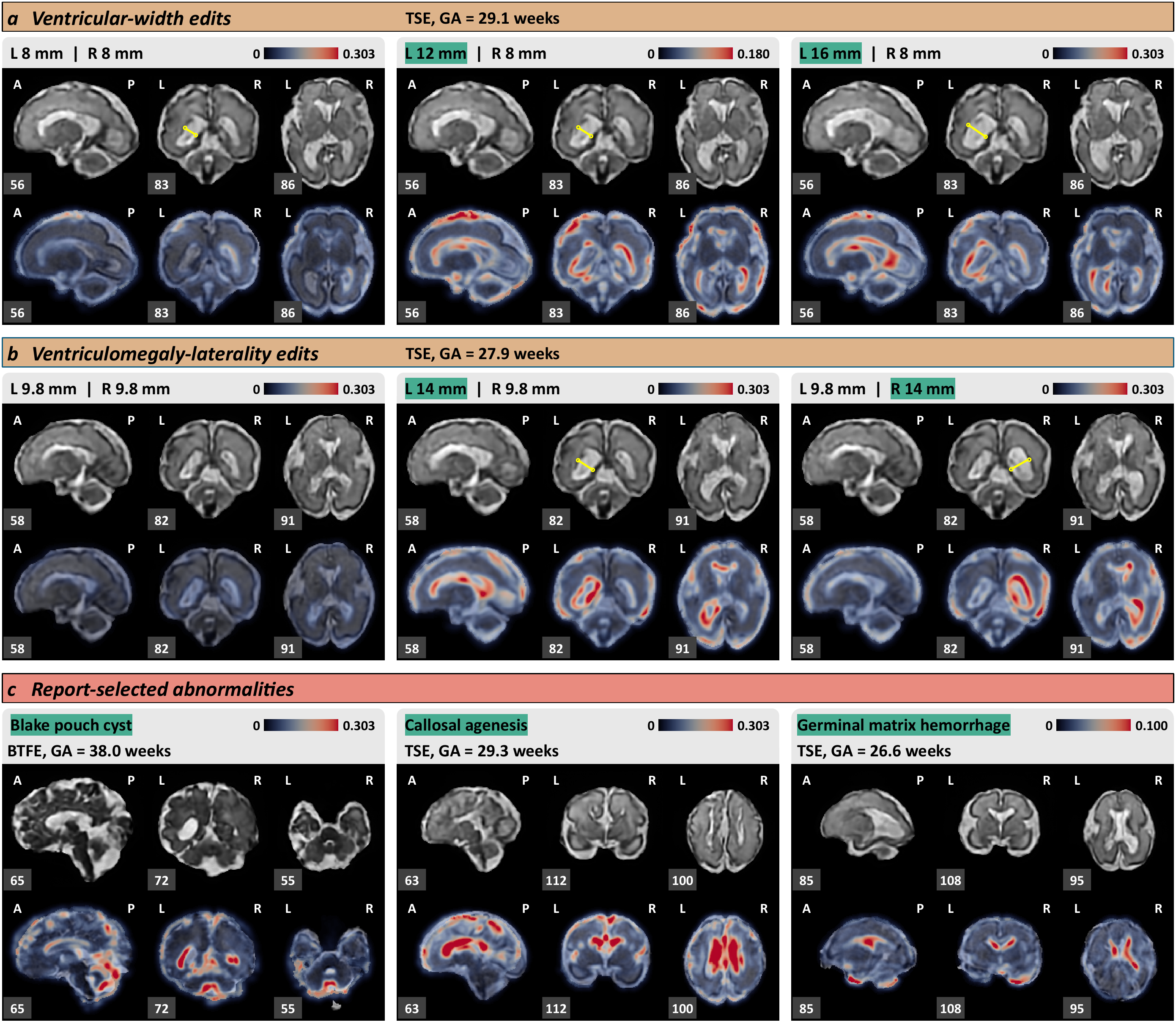}
\caption{Matched-seed counterfactual edits and brain-weighted local RMS difference heatmaps. \textbf{a} Left atrial width edits with the right side fixed. \textbf{b} Unilateral dilatation edits widening either side while holding the opposite side fixed. \textbf{c} Focal abnormality cases of Blake pouch cyst, callosal agenesis, and germinal matrix hemorrhage.}\label{fig:cf}
\end{figure}

\begin{figure}[!t]
\centering\includegraphics[width=\linewidth]{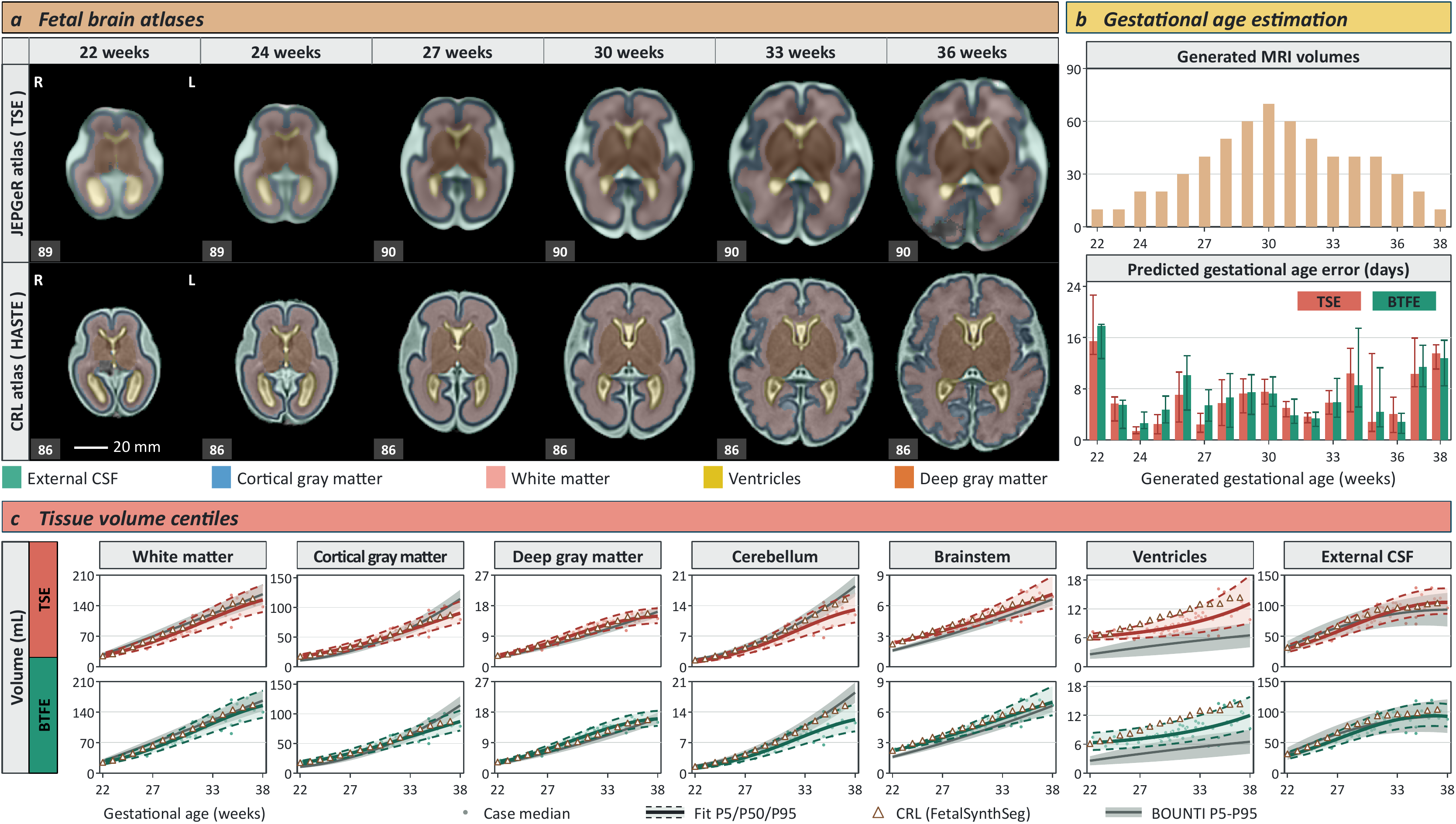}
\caption{Developmental evaluation across 600 normal-report cases. \textbf{a} CINeMA~\cite{cinema} atlases built from 300 JEPGeR TSE volumes and age-matched CRL HASTE atlases with FetalSynthSeg overlays. \textbf{b} Weekly volume counts  and median FeTool GA errors with interquartile ranges by sequence. \textbf{c} Fitted 5th, 50th, and 95th tissue-volume centiles alongside resegmented CRL templates (triangles) and BOUNTI 5th--95th reference bands (gray; lateral ventricles only in the ventricular plot).}\label{fig:growth}
\end{figure}

\subsection{Controlled Biometric Edits}
To test whether edits affected the intended anatomy, we varied the target width, the side of dilatation, or a single report finding with random seeds fixed (Fig.~\ref{fig:cf}). At 29.1 weeks (TSE), the atrium of the left lateral ventricle widened progressively as its target increased from 8 to 12 to 16\,mm with the right target fixed at 8\,mm (Fig.~\ref{fig:cf}a). At 27.9 weeks (TSE), we set both targets to 9.8\,mm and then raised either the left or the right target to 14\,mm in separate syntheses. Dilatation shifted to the specified side, with little visible change in adjacent sulci (Fig.~\ref{fig:cf}b). The heatmaps in Fig.~\ref{fig:cf}a and b highlight changes near the targeted ventricle, consistent with side-specific control in these examples.

For each of three reports (Fig.~\ref{fig:cf}c), we used the same seed to generate one volume from the original report and another after replacing only the abnormality clause with a normal finding. After Gaussian smoothing ($\sigma=1.5$ voxels), we mapped brain-weighted local root-mean-square (RMS) intensity differences between the two volumes. For a Blake pouch cyst (BTFE, 38.0 weeks), differences clustered in the posterior fossa. For agenesis of the corpus callosum (TSE, 29.3 weeks), they followed the periventricular midline. For right germinal matrix hemorrhage (TSE, 26.6 weeks), changes clustered in the subependymal region near the atrium of the right lateral ventricle.

\subsection{Developmental Trajectories}
GA-related changes in the synthesized brains resembled those in reference atlases (Fig.~\ref{fig:growth}). Specifically, we generated 600 volumes from 60 test cases with normal reports (22 weeks and 2 days to 38 weeks), using five seeds per sequence. Averaging GA predictions from three frozen FeTool 3D residual regressors yielded an MAE of 6.75 days (Fig.~\ref{fig:growth}b). To estimate developmental centiles, we segmented each volume with FetalSynthSeg and fitted Royston-Wright quadratic models to log-transformed tissue volumes~\cite{royston}. In both sequences, the volumes of white matter, cortical gray matter, cerebellum, and brainstem increased monotonically with GA, consistent with the CRL v4.1 atlas templates~\cite{atlas,atlaspaper} and BOUNTI 5th--95th reference centiles~\cite{bounti}.

\subsection{Blinded Radiological Assessment}
To assess diagnostic interpretability, realism, and report agreement, we conducted a blinded reader study (Table~\ref{tab:reader}). A senior radiologist (Reader~1, 10 years of experience) and a trained medical student (Reader~2, 2 years of experience) independently reviewed acquired MRI volumes and their JEPGeR counterparts from 44 test cases in random order. On 5-point scales, they rated image quality and perceived realism before seeing the report and assessed concordance after reading it. Mean quality scores for generated volumes were near the diagnostic interpretability threshold of 3. Readers~1 and~2 judged 81.8\% and 70.5\% of generated volumes diagnostically interpretable, respectively. For distinguishing acquired from generated MRI, the area under the receiver operating characteristic curve (AUC) was 0.72 for the radiologist and 0.51 for the student (near chance). Mean report agreement scores were 4.02 and 3.61 for JEPGeR versus 4.50 and 3.93 for acquired MRI. Each reader rated 43 of 44 generated volumes (97.73\%) as report-concordant ($\geq3$).

\begin{table}[!htbp]
\caption{Blinded assessment of acquired and generated MRI from 44 test cases. On the 5-point scales, scores $\geq3$ indicate diagnostic interpretability for image quality and concordance for report match. AUC measures discrimination by perceived realism, with acquired MRI as the positive class. Brackets show paired bootstrap 95\% confidence intervals.}\label{tab:reader}
\centering\fontsize{9pt}{9.4pt}\selectfont\setlength{\tabcolsep}{2.2pt}\setlength{\aboverulesep}{0.30ex}\setlength{\belowrulesep}{0.32ex}
\begin{tabular*}{\linewidth}{@{\extracolsep{\fill}}llcccccc@{}}
\toprule
 & & \multicolumn{2}{c}{\textbf{Image quality}} & \multicolumn{2}{c}{\textbf{Perceived realism}} & \multicolumn{2}{c}{\textbf{Report match}}\\
\cmidrule(lr){3-4}\cmidrule(lr){5-6}\cmidrule(l){7-8}
\textbf{Reader} & \textbf{Source} & \textbf{Mean} & \textbf{$\ge$3} & \textbf{Mean} & \textbf{AUC} & \textbf{Mean} & \textbf{$\ge$3}\\
\midrule
Reader 1 & Reference & $3.98\pm0.95$ & 88.6\% & $3.61\pm1.42$ & 0.72 & 4.50 & 97.73\% \\
 & \methodname{} & $3.05\pm0.65$ & 81.8\% & $2.61\pm0.89$ & $[0.62,\,0.82]$ & 4.02 & 97.73\% \\
\addlinespace[1pt]
Reader 2 & Reference & $3.52\pm1.02$ & 79.5\% & $2.84\pm1.38$ & 0.51 & 3.93 & 100.0\% \\
 & \methodname{} & $2.95\pm0.78$ & 70.5\% & $2.77\pm1.10$ & $[0.39,\,0.63]$ & 3.61 & 97.73\% \\
\bottomrule
\end{tabular*}
\end{table}

\section{Conclusion}
We proposed JEPGeR, a report-guided 3D fetal brain MRI generation framework integrating joint-embedding prediction and conditional flow matching with dual-level semantic fusion, 3D layout conditioning, and predicted feature decoder modulation. Extensive experiments on test cases demonstrated that, compared with seven adapted baselines, JEPGeR achieved the best volumetric and paired image fidelity, tissue anatomical overlap, image-report alignment, and ventricular biometric accuracy in both TSE and BTFE. Blinded radiological assessment further confirmed high report concordance (97.73\% per reader) and diagnostic interpretability for most synthesized volumes. Overall, JEPGeR holds promise for alleviating fetal MRI data scarcity and enabling controllable synthetic cohorts for studying prenatal brain development and congenital anomalies.

\clearpage

\begin{credits}
\subsubsection{\ackname} Anonymized for double-blind review.

\subsubsection{\discintname}
The authors have no competing interests to declare that are relevant to the content of this article.
\end{credits}

\bibliographystyle{splncs04}
\bibliography{references}
\end{document}